%% file: paper.tex
\documentclass[10pt]{article}
\usepackage[margin=.83in]{geometry}
\usepackage{amsmath,amssymb,booktabs,graphicx}
\ifdefined\XeTeXversion
  \usepackage{fontspec}
\fi
\usepackage[hidelinks]{hyperref}
\newcommand{\E}{\mathbb E}
\newcommand{\Prb}{\mathbb P}
\newcommand{\TV}{\operatorname{TV}}

\title{Certifying Remaining AUC with Selective Verification}
\author{Peida Li\\\small School of Basic Medical Sciences, Peking University, Beijing, China}
\date{}

\begin{document}
\maketitle
\begin{abstract}
We give finite-sample upper limits on optimal area under the receiver
operating characteristic curve (AUC) using partially verified outcomes
and a declared measurement process. A common confidence event covers
reports chosen after verification. For continuous Gaussian
measurements, calibrated noise and audited class moments bound the
performance of all scoring rules. Verification can tighten the
certificate through audited label proxies. In simulation, verification
supported decisions for adaptive reports beyond their geometric
limits. In the weak-signal regime at 4,096 labels, a simultaneous
pair-distance bound matched the determinant's decisions and the
determinant gave narrower limits. We studied two held-out sensing
rosters with one controlled
Gaussian release per record. With 35\% verification, geometry
conditioned on revealed labels excluded AUC above 0.70 on all
32 chemical-sensor audits. A separate proxy analysis resolved three
smartphone audits that this geometry left open. At higher noise,
unlabeled geometry alone excluded the threshold in both rosters.
Lower limits on achieved AUC turn these upper limits into certificates
for the remaining improvement of an existing score.
\end{abstract}

\section*{Introduction}

A fitted model scores well when it exploits information present in the
recorded measurements. In a laboratory, clinic or monitoring system, a
different question determines whether further modelling or verification
is worth the effort. How much ranking information can the measurements
possibly contain? Candidate scores built from products, nonlinear
transformations and interactions can improve while remaining below a
shared information limit. Direct comparisons of achieved performance
give lower bounds on that limit.

Let \(W\) denote the complete deployment measurement and \(Y\) a
binary reference outcome. The Bayes AUC is the optimal AUC over all
measurable scores of \(W\). Ordering by conditional risk attains it
\cite{menon}. For nested measurement sets, its difference is an
algorithm-agnostic increment in discrimination \cite{williamson}. In
the finite-state setting, the count-based method of version 1 bounds
this difference with partially verified labels \cite{earlier}. Large
continuous panels can have nearly unique input rows. Auditing cell
means alone can leave arbitrary within-cell risk variation compatible
with the data.

For a named score \(s\), the remaining AUC is \(A^*(W)-A(s)\).
An upper limit \(U\) on \(A^*(W)\) and a lower limit \(L_s\) on
the score certify at most \(U-L_s\) further improvement. For example,
one phone audit of 490 outcomes gave \(U=0.65607\) and \(L_s=0.56703\)
at outward display precision,
leaving at most 0.08903 above the independently developed score at
the specified noise setting, computed from the unrounded endpoints.
In that setting the unlabeled geometry itself puts the ceiling below
0.70. Using all labels reduces the numerical reference for the
remaining gain to an upper limit of 0.00925.

In version 1, case counts constrained the possible best ranking of the
recorded finite states. A clinical audit reached joint decisions about
the original and expanded measurement sets at 2,084 verified
outcomes under cell-equal allocation. The same thresholds first
resolved at 2,292 outcomes under proportional allocation on the
tested grid. This version retains the finite-state target and develops
an additional certificate for continuous measurement.

We extend the selective-verification framework by using independently
supported measurement information. A bounded conditional density
embedding yields one confidence event for all reports of a noisy
parent measurement. For Gaussian outputs, the resulting bounds use
class moments and a calibrated noise scale. A second approach uses a
frozen, whole-roster outcome proxy and estimates its class-specific
disagreement by random verification. Because the best AUC concerns the
verified outcome and all rankings, the proxy enters the audit through
its checked error. A separate verified score establishes an attainable
lower limit. We compare these paths on known-truth tasks and on two
external sensor rosters.

Prediction-powered inference uses a small labeled sample to correct
estimates based on a larger set of predictions \cite{ppi}. Here
verified disagreements control the class distributions entering
the optimal-ranking functional. The measurement channel can contract
those disagreements before they affect AUC. The independently developed
score supplies its own performance interval.

\section*{Results}

\subsection*{A certificate for every use of the measurement}

For each class let \(P_y\) be the conditional law of \(W\). If scores
that tie get half credit, then
\begin{equation}
 A^*(W)=\tfrac12+
 \tfrac12\TV(P_1\otimes P_0,P_0\otimes P_1).
 \label{eq:auc}
\end{equation}
The two terms inside the distance correspond to reversing a case and
control. The likelihood-ratio test on the pair orders them by their
individual likelihood ratios. This identifies a scalar ceiling that
covers every score using the same inputs.

Suppose a reference measurement \(X\) produces \(W\) by a conditional
law \(K_X\) independent of \(Y\) given \(X\). Write \(k_x\) for its
density relative to the same probability reference \(Q\). Selective
outcome verification estimates the mean embedding
\(f_y=\E[k_X\mid Y=y]\) in a Hilbert space \cite{gretton,tolstikhin}.
If the input embeddings have a bounded radius, a concentration bound
for their class averages gives two errors \(\epsilon_y\). Every
reported measurement \(T(W)\) replaces \(f_y\) by its conditional
expectation under \(Q\). Those conditional-expectation operators are
contractions. On the one event that bounds both parent errors, the
same errors hold for all reports, including one chosen after
verification.

For any particular report, the square norm of its antisymmetric pair
density is twice the determinant of the two class densities' Gram
matrix. The deterministic conversion from Gram matrix and error
radii to an upper AUC follows from \eqref{eq:auc}. When the two
feature spaces are nested, an orthogonal residual of the pair density
also bounds the gain. A current frozen score with independently
verified AUC lower limit \(L_s\) admits improvement of at most
\(U-L_s\) on the joint event.

A direct bound based on the distance between the two class density
means inherits the same joint event. It controls the swapped pair
distance by coupling its two coordinates. Our determinant conversion
uses the norm of the antisymmetric pair density itself and also
supports a residual bound between nested reports. Comparing both
conversions under shared and separate error allocations distinguishes
these two aspects of the method.

\subsection*{Computing limits for Gaussian measurements}

For a declared Gaussian release \(W=X+\sigma Z\), whitening the noise
gives the exact density inner product
\(\langle k_x,k_{x'}\rangle=\exp(x^\top x'/\sigma^2)\). Gaussian
Hermite moments provide a deterministic truncation error. The first
two moments suffice to form the multivariate approximation used here.
The first one-dimensional bank uses degree ten and the sphere bank uses
degree eight. A direct
Gaussian overlap bound supplies a structure-only comparison. The
noise floor can come from a confidence interval obtained using paired
independent measurements. Candidate-specific scale transfer is
immediate for affine projections. The parent bound remains valid for
further post-processing. The experiment defines all measurements
available at deployment, including whether there are additional
releases.

We froze 128 directions in a mixture with three relevant coordinates
and a bounded high-dimensional parent. Of these, 86 had population AUC
at most 0.60. At 4,096 verified outcomes, the shared procedure
excluded AUC above 0.60 for a mean of 34.09 of these 86 directions.
Separate simultaneous intervals, each using its own candidate radius,
excluded 31.05. The shared and separate direct density
comparisons excluded 21.98 and 21.00, respectively, on their
corresponding concentration events. A simultaneous pair-distance
comparison excluded 2.02 at threshold 0.60, with median numerical
slack 0.0424 over the 128 truths, compared with 0.0524 for the shared
determinant. The structure-only limit excluded none. All methods
simultaneously covered the 128 directions in all 128 replicates.
At 512 labels, the separate determinant excluded
2.61 low-ceiling directions on average and the shared method excluded
none. The shared event also covered the audit-selected additional
direction in every replicate. That selection did not enter the
fixed-bank comparison.

A follow-up removed the low-dimensional support of that experiment.
The bounded reference lies on a sphere in 64 dimensions and the 512
report directions span all 64 dimensions. Both procedures use the
same known radius and an overall 95\% AUC upper guarantee. The
512 true AUCs range from 0.50001 to 0.50445 and the threshold is
0.55. At 4,096 labels the shared determinant excluded all 512 in
each of 48 trials and its separate-error counterpart excluded none.
Using the shared event with the direct density comparison excluded
203.96 on average. The pointwise distance procedure also excluded
all 512 at 4,096 labels and led at 2,048 labels. The apparent sample
saving relative to the separate determinant concerns that error
allocation. Table~\ref{tab:sphere} separates it from performance
relative to other conversions. The fixed family experiments provide
upper limits for the individual reports. A joint report uses its own
joint measurement bound.

In fresh audits of the continuous sphere, each method evaluated the
same direction chosen from the full audit. In the weak-signal regime,
the rule removed the verified centroid direction from a frozen dense
direction. At 4,096 labels, the determinant, class-density distance,
and direct pair-distance bound excluded AUC above 0.55 on all 48
audits. Their median widths above 0.5 were 0.03539, 0.04767 and
0.04448, respectively. Pair moments and support geometry made no
exclusions. At 8,192 labels, the direct pair method resolved all 48
audits and both embedding methods resolved 46. The latter used the
geometry fallback twice after unresolved energy calculations
(Table~\ref{tab:adaptive_sphere}).

Two further regimes selected the verified centroid direction and
placed its population AUC near both sides of 0.55. Across all budgets,
the selected truth brackets lay within 0.54600--0.54804 and
0.55386--0.55601. Every method covered each selected truth bracket.
At 8,192 labels, the direct pair bound had median upper endpoints of
0.57270 and 0.58433 in the two regimes, respectively. All procedures
abstained at 0.55 in both regimes. Appendix~\ref{sec:simulation-designs}
gives the simultaneous pair bound and the truth calculation.

\begin{table}[htbp]
\centering
\small
\begin{tabular}{lrrr}
\toprule
Procedure & 2,048 labels & 4,096 labels & 8,192 labels\\
\midrule
Determinant            & 0.05055 (0) & 0.03539 (48) & 0.02485 (46)\\
Class-density distance & 0.06672 (0) & 0.04767 (48) & 0.03395 (46)\\
Direct pair distance   & 0.05360 (0) & 0.04448 (48) & 0.03824 (48)\\
Pair moments           & 0.09995 (0) & 0.08371 (0)  & 0.07097 (0)\\
Support geometry       & 0.28166 (0) & 0.28166 (0)  & 0.28166 (0)\\
\bottomrule
\end{tabular}
\caption{Median width from 0.5 to the upper endpoint for the
audit-selected report in the weak-signal sphere experiment. Each
procedure uses the same 48 audits. Each label-based bound has at least
95\% coverage over directions for its own procedure. Parentheses give counts excluding
AUC above 0.55. The direct pair method made the only unmatched
exclusions among the two embedding methods and the direct pair method,
resolving two additional audits at 8,192 labels.}
\label{tab:adaptive_sphere}
\end{table}

Guarding near-cancellation in the finite-precision computations
removed nine candidate-mask exclusions at 0.60 relative to the
unguarded calculation. It reduced the number of exclusions in
13 method-mask combinations at 0.55. The original real-data
calculation paths retained their threshold decisions at 0.70.
Incorporating the free geometry bound changes which decisions
can be made using those paths.

The direct integration of the pair density tests the numerical
loss from using Gram matrices. In the 128-direction experiment
with 4,096 labels, the shared-event and separate-event integrations
excluded 41.66 and 36.35 directions on average, with median excess
upper limits of 0.04184 and 0.04598 over the true AUC. The two
determinant procedures excluded 34.09 and 31.05. At 512 labels
the separate integration excluded 2.92 and the shared integration
excluded none. All four procedures simultaneously covered every
direction in every audit. At 4,096 labels, the reference run recorded
median conversion times of 34.973 ms for direct integration and
0.239 ms for the determinant. Each calculation processed the 128
frozen and two selected directions after forming common coefficients.
Integration is useful for a one-dimensional
report. The determinant avoids a grid and also supplies the
nested-measurement residual in multivariate Gaussian coordinates.

For an audit-selected direction on the eight-state reference, we
compared two approaches that permit selection after verification.
One transfers a bound on class-density embeddings from the full
measurement. The other uses the same audited class counts to build a
joint confidence region on the eight-state class distributions and
propagates it through the chosen Gaussian projection. Both use the
same scale interval and 95\% overall confidence. The direction follows
the empirical centroid difference, with the first frozen direction as
the fallback if a class is absent or the centroids agree. A second rule
removes the empirical centroid direction from a frozen coordinate
direction and normalizes the remainder. It uses the frozen coordinate
when the remainder vanishes. Both rules use the same class samples,
calibration and confidence events.
For the centroid direction at 4,096 labels, the median truth was
0.63365. The full measurement's geometry limit exceeded the truth
by 0.14746 at the median. The chosen direction's geometry and both
shared embedding conversions gave the same median excess of 0.03402.
Their limits agreed on all 128 matched audits. The finite-state
comparison tightened the direction's geometry on 111 audits and had
median excess 0.03148. At 512 labels the chosen direction's geometry
and all label methods gave median excess 0.04122. All upper limits
for this direction were above 0.60 and 0.65.

For the orthogonal rule, the median selected truth was 0.50168 at
4,096 labels. The full and projected geometries had median excess
0.27961 and 0.16360. The shared determinant tightened the projected
geometry and excluded AUC above 0.60 on all 128 audits, with a median
excess of 0.03467. At 512 labels it tightened the projected geometry
on 127 audits and excluded AUC above 0.65 on those 127. Both geometry
limits were above 0.65 on every mask. Each method covered both
selected directions throughout these comparisons.
The finite-state method excluded AUC above 0.60 on 127 and 128
orthogonal audits at 512 and 4,096 labels, respectively. At 4,096
labels its median excess was 0.02126. The shared integral tightened
the projected geometry and crossed 0.60 on 86 orthogonal audits
at that budget. The fixed-bank finite-state comparison excluded
10.38 and 45.17 low-ceiling directions on average at the two budgets.
Its advantage uses the known eight-state reference support.

\begin{table}[htbp]
\centering
\small
\begin{tabular}{lrrr}
\toprule
Procedure & 2,048 labels & 4,096 labels & 8,192 labels\\
\midrule
Shared determinant    & 0 (0) & 512 (48) & 511.96 (46)\\
Separate determinant  & 0 (0) & 0 (0) & 511.96 (46)\\
Shared class distance & 0 (0) & 203.96 (0) & 511.96 (46)\\
Separate class distance & 0 (0) & 0 (0) & 53.15 (0)\\
Separate pair distance & 293.23 (0) & 512 (48) & 512 (48)\\
\bottomrule
\end{tabular}
\caption{Mean number of excluded directions and, in parentheses, number
of trials excluding all 512 at threshold 0.55. The banks use the same 48
audits per budget. Each procedure covered all directions in every trial.}
\label{tab:sphere}
\end{table}

The two-variable product example probed whether strong effects could
remain hidden after the set of possible scores was enlarged. Each
individual coordinate had true AUC 0.5. With both coordinates the
complete-reveal AUC benchmark was 0.56692
(\([0.56475,0.56910]\), numerical confidence 99.99\%).
In 512 dimensions, the ordinary product and the analytic likelihood
ordering gave median holdout AUCs of 0.56802 and 0.56795. The
parent upper limit was 0.70106 at the median and covered the
benchmark bracket in all 32 replicates. The other 510 variables were
independent nuisances in that experiment. Those variables contributed
to the parent bound. A stress test augmented the reference vector
with a zero fourth coordinate and added \(1.10(2Y-1)e_4\) to each
release. The offset cancels in paired differences. Ranking by the
fourth measured coordinate alone attains
\(\Phi(\sqrt2\,1.10)\), about 0.940. The incorrect class-independent
certificate fell below this attainable value in all 128 trials.
The scale audit therefore requires the stated conditional mechanism.

\subsection*{Reference geometry and verified labels supply different evidence}

On a fixed roster, an early model or operational label can supply
proxy outcomes on all records. Random verification bounds the class
counts inside the two proxy groups. The overlap of proxy and true
classes bounds the TV distance between their reference conditional
distributions. After the noisy measurement, a known contraction
coefficient reduces those distances. We can therefore transfer an
upper limit from the proxy-labeled mixture and independently audit a
frozen score with the true outcome. A poor proxy yields a wide
correction. The construction allows differential mistakes and needs
no calibration model for their probability.

\input{real_results.tex}

\begin{figure}[htbp]
\centering
\includegraphics[width=\linewidth]{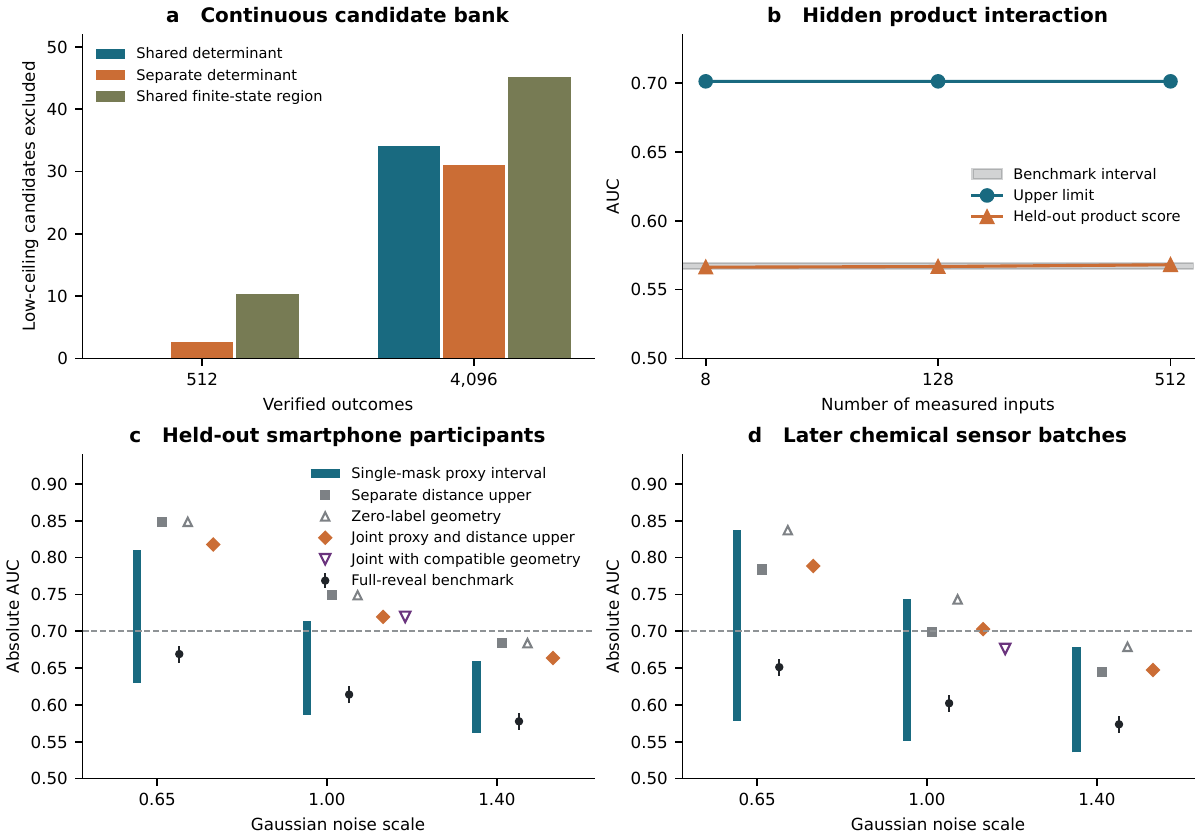}
\caption{\textbf{Verification with continuous and composite measurements.}
\textbf{a}, Exclusions among 86 low-ceiling directions at the two
label budgets. The finite-state analysis uses the known eight-state
reference support and shares one confidence region across directions.
\textbf{b}, Median full upper limits and independent
score estimates as nuisance dimensions increase. The shaded band is
the numerical benchmark. \textbf{c}, Participant-held-out smartphone
results and \textbf{d}, time-held-out chemical sensor results with
one mask of 35\% of target outcomes for both endpoints. Points show
full-reveal Monte Carlo estimates, their black bars show numerical
uncertainty, and blue segments show median endpoints for the
single-mask proxy procedure. Squares show the separately budgeted
case--control distance upper limit and open triangles show the
label-free geometry limit. Diamonds show the upper limit that permits
choosing between proxy and sampled distance after verification.
The downward triangle adds geometry with compatible labels to the
choice at the primary scale. Both choices use the same joint error
allocation.
At the primary scale the separate distance procedure excluded AUC
above 0.70 on 20 of 32 gas masks. Joint choice between proxy and
sampled distance did so on 4 of 32 and adding compatible geometry
raised that count to 32.}
\label{fig:evidence}
\end{figure}

\section*{Discussion}

The fixed roster and the data-generating population are two different
applications of the guarantee. In the population analysis the verified
reference outcomes are i.i.d.\ draws. In the public sensor experiments,
the outcomes are fixed attributes of a held-out roster and verification
is random sampling without replacement. Reported AUCs for the noisy
interface average fresh releases for a case and a control from the
target roster. The experiment with overlapping smartphone windows
uses design-based inference and establishes a participant-held-out
case study. Future-population certification requires a sampling or
transport design for those users.

The quality target follows the interface. The full Gaussian vector
includes all input coordinates, and one confidence event covers
projections of that vector. Native sensors can have systematic or
outcome-related errors. Independent paired readouts quantify the noise
component separated by the measurement design. Retaining a native
input, an additional measurement or a missingness indication with
outcome information defines a different parent. Without credible
shape information, arbitrarily fine outcome variation leaves the
population upper limit at one. We prove this with a mixture of
high-AUC alternatives, whose joint sample law approaches the null
when same-block collisions are unlikely.

The approach can also use externally justified risk ranges, including
deterministic finite instrument states. The finite-state
selective-verification strategy uses compatible case counts directly.
For continuous measurement, a density or quality envelope limits
variation between observed audit cells. Data from the two sensor
rosters illustrate both the opportunity and its cost. A proxy with
little verified disagreement can turn the same label budget into a
decision. Large disagreement, few labels or small noise levels may
leave a wide interval. Product and higher-order scores can be trained
after the target is fixed, evaluated independently and compared with
the same upper limit.

\section*{Methods summary}

We used exact stratum-conditional hypergeometric inversion for the
proxy audit. The Gaussian certificate uses class mean embeddings,
a finite Hermite truncation allowance, a bounded-difference error
radius and a deterministic overlap bound. Upper limits and independent
score lower limits use a 5\% total error allocation for each declared
analysis. In the disjoint proxy follow-up, 1.0\% covers the three scale
intervals, 0.5\% covers the six proxy-oracle Monte Carlo evaluations,
2.0\% covers the two proxy-stratum counts and 1.5\% covers the
independent score evaluation. The count and score events are each
shared across all three scales within the proxy method. For the two
proxy quality levels, comparisons use separately reported intervals.
In the single-mask analysis, the two endpoints use the same 3.5\%
count event. This analysis keeps the scale and Monte Carlo budgets.
The score is the same independently developed frozen rule.
To allow post-audit choice of upper, the combined analysis allocates
2.0\% to the common count event and 1.5\% to the pair-distance
limits. It retains the scale and proxy simulation allocations.
Each main sensor benchmark used 32,768 independent complete-reveal
case--control pairs per scale, and simultaneous 99.9\% numerical
confidence across its three scales. All sensor studies report the
matched verification masks and reference provenance. Full proofs and
replay procedures follow.

\section*{Data and code availability}

The public sensor data are the UCI Human Activity Recognition Using
Smartphones \cite{har} and Gas Sensor Array Drift \cite{gas} archives.
The reproducibility material gives archive URLs and input checksums,
masked audit code, reference calculations and per-draw results. It
includes a synthetic-only replay and a replay that uses the public sensor
files. The finite-count implementation and evidence from version 1 are
available through the earlier repository \cite{earlier}.

\clearpage
\input{appendix.tex}
\end{document}

%% file: real_results.tex
\paragraph{Who can use each measurement.}
The 561-feature smartphone study classifies stair direction. It has 2,059
eligible development windows from 21 participants and 891 evaluation
windows from nine different participants \cite{har}. The 128-feature gas
study distinguishes ethanol from ethylene, training on batches 1--8 and
evaluating on 1,316 recordings from batches 9--10 \cite{gas}.
Archive outcomes defined the two eligible binary rosters before masking.
Auditors could read each eligible reference vector and generate proxy
labels. The certified model received one Gaussian release per record,
after development scaling and a radial clip at norm 0.60.
A verification cost counts additional outcomes revealed from the
already eligible roster, with one window or recording per label.
The proxy and scoring rules were fitted only in development.
The audit procedure was developed after the direct-audit phone pilot
and evaluated on new masks of that roster. The later gas roster tests
the same procedure on a different sensing task. The finite-roster
distance refinement was evaluated on the existing masks as a follow-up
in both domains.

\begin{table}[htbp]
\centering
\small
\setlength{\tabcolsep}{3.6pt}
\begin{tabular}{lrrrrrll}
\toprule
Roster & Noise & Labels, 1/2 & \(G\) & Raw P/D & P/D with \(G\) & Joint \(U\) & Paired decisions\\
\midrule
Phone, primary & 1.00 & 311/622 & .749 & .715/.771 & .715/.749 & .720 (1) & 0/3/0/29\\
Gas, primary   & 1.00 & 460/920 & .743 & .792/.699 & .743/.699 & .703 (4) & 0/0/20/12\\
Phone          & 1.00 & 490/801 & .749 & .702/.757 & .702/.749 & .705 (7) & 0/13/0/19\\
Gas            & 1.00 & 723/1183 & .743 & .785/.689 & .743/.689 & .691 (32) & 0/0/32/0\\
Phone          & 1.40 & 311/622 & .684 & .660/.700 & .660/.684 & .664 (32) & 32/0/0/0\\
Phone          & 1.40 & 490/801 & .684 & .651/.690 & .651/.684 & .653 (32) & 32/0/0/0\\
Gas            & 1.40 & 197/657 & .679 & .717/.662 & .679/.662 & .666 (32) & 32/0/0/0\\
Gas            & 1.40 & 723/1183 & .679 & .710/.637 & .679/.637 & .639 (32) & 32/0/0/0\\
\bottomrule
\end{tabular}
\caption{Median bounds over 32 masks of each fixed roster. The first
label count is the size of the upper audit and also the total for a
single-mask interval. The second count includes the disjoint score
evaluation mask. The geometry limit \(G\) uses no audited outcomes.
P/D are proxy and finite-roster distance upper limits, shown before
and after incorporating \(G\). Paired decisions list both, proxy only,
distance only and neither excluding AUC above 0.70 after incorporating
\(G\). These methods have separate error allocations. Joint \(U\) divides a
common error budget across the candidate upper limits and its
parentheses show the resulting exclusions after choosing among them.}
\label{tab:sensor_audits}
\end{table}

\paragraph{What label verification contributes.}
At the primary noise scale 1.00, the refined label-free limits were
0.74889 for phone and 0.74331 for gas. At the 35\% audit budget,
the phone proxy and gas distance procedures excluded the 0.70
threshold on 3 and 20 masks, respectively. The jointly valid choice
procedure excluded it on 1 and 4 masks. The same procedure at the
55\% audit budget excluded it on 7 phone masks and all 32 gas masks.
These budgets were assessed separately. At the higher noise scale
1.40, the diameter-only limits were 0.71399 and 0.71732.
Using every unlabeled row tightened these limits to 0.69893 and
0.70935 by the top-half bound, and to 0.68381 and 0.67890 after
allowing for the feasible class sizes. Both higher-noise rosters
already supported the 0.70 exclusion without new target labels.
Both individual procedures can incorporate this limit at the same
confidence. Label verification can still give a smaller numerical
ceiling. At this scale the phone single-mask proxy \(U\) with 311
labels was 0.66011 at the median. The gas distance \(U\) was
0.66183 with 197 labels and 0.63713 with 723.

In the 490-label phone scenario, the disjoint interval used 801 total
outcomes and had median width 0.09288. The single-mask proxy interval
used 490 total outcomes and had median width 0.08369. At the first
mask, its outward-rounded interval was [0.56703, 0.65607]. The
unrounded endpoints give at most 0.08903 gain for the named score.
For the same score lower limit, the first-mask gain ceilings were
0.11678 with zero-label geometry, 0.10637 after fixing the verified
labels, and 0.10472 after adding the proxy count region. All four
calculations use the same calibrated scale. The count-region and
proxy calculations share the same audited count event. Across the
32 masks, the median ceilings were 0.11607, 0.10602, 0.10402 and
0.08369 for these three geometry limits and the proxy certificate,
respectively. At the illustrative gain threshold of 0.10, each
geometry limit resolved zero masks and the proxy procedure resolved
all 32. These are paired comparisons of the upper calculation at the
same verified score lower limit.
The disjoint computation on this
mask had proxy embedding upper 0.69446 before applying the structure
limit and proxy simulation upper 0.65797 at outward precision. Proxy simulation set its
upper. With complete labels, the frozen score's expected AUC was
0.57997 and the upper end of the Bayes numerical benchmark was
0.58922, a difference of at most 0.00925 for that benchmark
analysis. The 32 single-mask proxy intervals contained the complete
reference bracket [0.57997, 0.58922]. The direct pair-distance
procedure yields an upper endpoint. The verified score uses the
common count box or the additional evaluation mask.

All 891 native phone rows were distinct, so the complete native
roster could be perfectly ranked using a state-specific label table.
The reported experiments address the declared single noisy release.
The phone proxy made 26 complete-reveal disagreements and the
degraded proxy made 224. The gas proxy made 114. With the common
error allocation at the primary 35\% setting, the combined analysis
chose the proxy simulation path on all phone masks and the distance
path on all gas masks.

In a fixed-roster reanalysis of the original 35\% masks at scale
1.00, we bound the maximum average distance payoff over compatible
unverified label assignments. Table~\ref{tab:compatible} shows the
effect of fixing the revealed labels and then adding the same proxy
count region as in the separate proxy analysis. The resulting geometry
bound resolved all 32 gas masks using only the revealed labels and
the full reference vectors. The proxy count region tightened it
further. Adding the compatible bound to the joint procedure retained
the 95\% guarantee and resolved 32 gas masks. In the phone roster,
the separate proxy procedure resolved three masks and joint choice
resolved one beyond either compatible-geometry analysis.

\begin{table}[htbp]
\centering
\small
\begin{tabular}{lrr}
\toprule
Evidence and calculation & Phone & Gas\\
\midrule
Unlabeled geometry & 0.74889 (0) & 0.74331 (0)\\
Geometry with revealed labels fixed & 0.73872 (0) & 0.68291 (32)\\
Geometry with revealed labels and proxy count region & 0.73479 (0) & 0.67582 (32)\\
Separate proxy upper & 0.71458 (3) & 0.74331 (0)\\
Separate sampled pair-distance upper & 0.74889 (0) & 0.69931 (20)\\
Joint choice and compatible geometry & 0.71958 (1) & 0.67600 (32)\\
\bottomrule
\end{tabular}
\caption{Median upper limits and number excluding AUC above 0.70
among the same 32 masks per roster at 35\% verification and scale
1.00. The third row receives the count event of the separate proxy
analysis. For the last row we use the count event of the joint
allocation and include the compatible geometry in its minimum.}
\label{tab:compatible}
\end{table}

Outward distance and likelihood calculations preserved all existing
0.70 decisions before adding the compatible geometry comparator.
All 786,432 proxy pairs and 196,608 complete-reveal pairs were
resolved. Complete-reveal point estimates and interval endpoints
were unchanged at the stored precision. Both actual one-class audit
entry points returned structure limits in regression tests. Each
regular synthetic audit supplied both classes and a defined selected
direction.
Signed score probabilities were enclosed before lower-bound
aggregation. After scale and score arithmetic were revised, the
0.70 decisions and the example's 0.08903 gain ceiling agreed at the
reported precision. Of 16,384 shared-integral fixed reports at
4,096 labels, 16,107 used the computed value, 270 used tighter
geometry and seven used geometry after unresolved energy.

In a separate comparison of 128 projected phone reports at the
primary scale, all 4,096 candidate-mask upper bounds from each
simultaneous procedure exceeded the report reference brackets.
Separate bounds gave median upper limit 0.62612 versus 0.65503
for the shared bound, consistent with smaller candidate supports.

%% file: appendix.tex
\appendix
\section{One audit for all reported measurements}

Write \(Q\) for a common probability reference measure for a parent
measurement and \(k_x=dK_x/dQ\) for its conditional density at reference
input \(x\). Suppose \(\|k_x-k_\circ\|_{L^2(Q)}\le R\) uniformly under
the target input design for a known center \(k_\circ\). Let \(f_y=\E[k_X\mid
Y=y]\). For a Markov reporting rule \(T\), use the reference output measure
\(Q_T\) and the conditional expectation operator
\[
 {\cal P}_T f(t) = \E_Q[f(W)\mid T(W)=t] .
\]
Here the law in that expectation draws \(W\sim Q\) and then uses the same
reporting rule, including its independent randomization. Testing against a
bounded function of the report proves that \({\cal P}_T k_x\) is the output
density relative to \(Q_T\). Jensen's inequality proves that each
\({\cal P}_T\) is a contraction on \(L^2\). This is a pathwise statement
for all such operators.

For a simple random roster audit, condition on the observed case and control
sample sizes \(m_y\). Each class sample is uniform without replacement from
that class. An i.i.d.\ outcome audit similarly yields independent draws
within each class conditional on its size. With \(\widehat f_y\) the
average of \(k_X\) among the sampled class and \(\alpha\) the total audit
error, define
\[
 \epsilon_y=\frac{R}{\sqrt{m_y}}\left(1+\sqrt{2\log(2/\alpha)}\right).
 \tag{S1}
\]
For either design,
\(\E\|\widehat f_y-f_y\|^2\le R^2/m_y\). In the finite roster the variance
has the additional factor \((N_y-m_y)/(N_y-1)\) when \(N_y>1\).
Replacing one sample identity changes the norm by at most \(2R/m_y\).
For simple random sampling, couple the completions of the conditional
sampling histories by exchanging the two differing identities. At most one
occupied identity changes in the final sample. Each conditional increment
of the Doob martingale therefore has range at most \(2R/m_y\).
Hoeffding's exponential argument gives the deviation
\(R\sqrt{2\log(2/\alpha)/m_y}\) about the mean. Taking a union over
the two classes proves the joint event for (S1). If a class has no
sampled row, the direct class-mean and pair-distance calculations
return the structural or complete-roster geometry limit. A proxy
count audit can still process the observed stratum counts.
The synthetic banks return the diameter limit in this case and count
each fallback. A single-class evaluation has no empirical AUC point
estimate. Direct pairwise score evaluation then returns lower limit
zero. The proxy-count method in Appendix D may still bound the score
using the compatible labels of the full roster.

The class embedding errors are bounded by the same \(\epsilon_y\) after
every reporting rule, regardless of how a rule is selected from the audited
data. This allows a simultaneous minimum and data-dependent thresholds.
It covers functions of one declared parent release. A newly available
independent release or a raw bypass changes the parent measurement.

\section{From embedding error to absolute AUC and gain}

Let \(D_T=f_{1,T}\otimes f_{0,T}-f_{0,T}\otimes f_{1,T}\), with
\(f_{y,T}={\cal P}_T f_y\). Its \(L^1(Q_T\otimes Q_T)\) norm divided
by four equals \(A_T^*-1/2\). This follows from the optimal discrimination
between a case--control pair and its reversal. The optimal pair test compares
the two points' likelihood ratios, so it is realized by a single ranking.
If \(G_T\) is the Gram matrix of \(f_{0,T},f_{1,T}\), then
\(\|D_T\|_2^2=2\det G_T\).

For approximate class densities \(g_0,g_1\) and errors
\(\|f_{y,T}-g_y\|\le e_y\), let
\[
 E=e_0\|g_1\|+e_1\|g_0\|+e_0e_1 .
\]
Expansion of the antisymmetric tensor difference and the identity
\(\|(a\otimes b-b\otimes a)/\sqrt2\|_2^2 =
\|a\|^2\|b\|^2-\langle a,b\rangle^2\) bound its norm by \(\sqrt2 E\).
Consequently,
\[
 A_T^* \le \tfrac12+\frac{\sqrt{\det G(g_0,g_1)}+E}{2\sqrt2}.
 \tag{S2}
\]
Under a unit Gaussian reference, the linear part of the approximate
antisymmetric tensor is \(v^\top(Z-Z')\), where \(v\) is the difference of
the two first Hermite moments. This term contributes
\(\|v\|/(2\sqrt\pi)\) to the upper bound by Gaussian absolute integration.
Bound the orthogonal remainder with its \(L^2\) norm to obtain the
alternative expression
\[
 A_T^* \le \tfrac12+
 \frac{\|v\|}{2\sqrt\pi}+
 \frac{\sqrt{\det G(g_0,g_1)-\|v\|^2}+E}{2\sqrt2}.
 \tag{S3}
\]
The smaller of (S2) and (S3) is available on the same event.

The direct class-density comparison uses
\(d=\TV(P_{1,T},P_{0,T})=\|f_{1,T}-f_{0,T}\|_1/2\).
Independent coordinate couplings bound the swapped-pair TV by
\(1-(1-d)^2\), which gives \(A^*\le 1/2+d-d^2/2\).
With the same truncated estimates and errors, use
\(\|g_1-g_0\|_2+e_0+e_1\) for the \(L^1\) distance.
A second valid expression for the approximate-density part is
\(\sqrt{2/\pi}\|v\|+\sqrt{\|g_1-g_0\|_2^2-\|v\|^2}\) by Gaussian
integration of its linear term. The trials use the smaller of the
two expressions. The paired comparison varies this conversion and
the sharing of the error radius separately on the same audit.
Writing \(B\) for the smaller bound on the approximate-density part,
the conversion uses \(\bar d=\min\{1,(B+e_0+e_1)/2\}\) in
\(1/2+\bar d-\bar d^2/2\), which is increasing on \([0,1]\).

We also compute a bounded-error direct integral of the pair
density from the same truncated estimates. Let \(C\) denote a
grid of Gaussian cells and let \(g_y^C=\E_Q[g_y\mid C]\).
The integrals of each Hermite basis term over a cell are Gaussian
endpoint expressions. For \(k\ge1\) integrate
\(He_k(z)\phi(z)=-\{He_{k-1}(z)\phi(z)\}'\).
The constant term uses the Gaussian cell mass. Use the resulting
cell masses of \(g_0,g_1\) to sum the absolute pair determinants.
The remaining pair \(L^2\) norm is
\(\sqrt{2(\det G(g_0,g_1)-\det G(g_0^C,g_1^C))}\)
by orthogonal projection. Adding this error to the cellwise \(L^1\)
sum gives an upper bound on the original integral. This rule uses
the same perturbation term \(E\) as (S2) and (S3), and has quadratic
cost in the cell count on top of the common estimates. The
reported comparison uses 120 interior cells on \([-6,6]\) and two
tail cells.

We protect calculations close to cancellation in binary64. If \(r\)
is the largest scaled reference norm used in a calculation, the
truncated density norm is bounded by \(e^{r^2/2}\).
We use an energy guard proportional to \(e^{2r^2}\gamma_m\), where
\(\gamma_m=mu/(1-mu)\), \(u=2^{-53}\), and \(m\) upper-bounds the
coefficient or inner-product operation count. The guard accounts
for both products in the determinant and for computing the retained
features. We increase energy endpoints used in positive terms
and decrease any subtracted energy. The grid integral includes
a further guard for normalization by Gaussian cell masses.
When energy does not resolve above its guard, or is non-finite,
the absolute calculation uses the Gaussian support limit.
The nested version uses the universal maximum of one half.
The regression with two shifted Gaussian laws at \(\pm10^{-9}\)
has analytic optimum \(\Phi(\sqrt2\,10^{-9})\).
Each conversion records whether the calculation resolved the energy,
whether a valid geometry limit was tighter, and whether the energy
instead required a fallback. The experiment records missing classes,
unavailable calibration and undefined reference truths separately.
A fallback with a valid upper limit and a defined truth remains
in the coverage denominator.

For a nested affine projection \(B\) of \(T\), the corresponding pair
operator is orthogonal projection. It sends \(D_T\) to \(D_B\).
The difference of the absolute dispersions is at most
\(\|D_T-D_B\|_1/4\). Replace the empirical determinant in (S2) by the
difference of the empirical determinants. In (S3) also replace the first
moment energy by its difference between the two spaces. Projected
approximations use the same audit and Hermite degrees, so the projected
remainder of the error is bounded by the original error. The resulting
number bounds \(A_T^*-A_B^*\). It conditions on the same measurement noise
for the two nested projections. For an unknown scale we use the monotonic
absolute bound and an independent lower bound on the actual baseline to
certify incremental gain. Two differences of monotone AUCs can have a
nonmonotone difference as noise changes.

\section{Gaussian measurement and numerical computation}

After centering and rescaling let \(W=X+Z\) with standard normal \(Z\) and
input norm at most \(r\). Then
\[
 k_x(w)=\exp(x^\top w-\|x\|^2/2),\qquad
 \langle k_x,k_{x'}\rangle_Q = \exp(x^\top x'),\qquad
 R=\sqrt{\exp(r^2)-1}.
\]
The likelihood ratio generating function expands into orthogonal
multivariate Hermite polynomials. The squared remainder after degree
\(h\) is \(\exp(\|x\|^2)-\sum_{j=0}^h \|x\|^{2j}/j!\).
The average of the individual square roots bounds the remainder norm of a
class mixture. First moments and raw second moment matrices give the
degree-two Gram matrix. For one-dimensional channels we use degree ten.
The separate full-dimensional sphere experiment uses degree eight.
For an affine projection, first whiten the marginal noise and then use
orthonormal row directions; rank-deficient reports use the image space.
Our examples use coordinate subsets and orthogonal projections. The main
guarantee holds for general reporting operators. Computing their projected
Gram matrix can require additional integration.
For an affine report, we enclose the projection of every reference
row and the norm of the direction that scales its noise. The outer
endpoints give a radius and a diameter directly. For an approximate
scaled reference mean displaced by at most \(\delta\), the
Gaussian density embedding changes in norm by at most
\(\delta \exp(r^2/2)\sqrt{1+r^2}\), where the path of means lies in
the radius-\(r\) interval. Differentiating the inner product
\(\exp(xx')\) in both arguments gives the squared derivative norm
\(\exp(x^2)(1+x^2)\). We add the projection allowance to the
sampling radius in both classes. An unresolved calculation retains
the outward geometry or the universal ceiling. The affine report
is the specified projection of the parent continuous release.
Rounding that scalar after projection preserves its upper limit.
Before forming a dot product or a norm, the implementation multiplies
the direction by a power of two chosen from its largest component.
The scaled direction has a largest magnitude in \([1/2,1)\) and
is accepted only if reversing the scaling restores every component.
The rescaling preserves both the normalized projection and the
ordering of the named score. An unrepresentable direction gives
the universal upper limit and a zero score lower limit.

If the reference support has diameter \(b\) in noise units, write the
swapped pair law as a mixture over a case and control reference input.
Conditional on those inputs, the two equal-covariance Gaussian laws have
mean separation \(\sqrt2\|x-x'\|\). Their total variation is
\(2\Phi(\|x-x'\|/\sqrt2)-1\). Convexity of total variation gives the
structure-only AUC upper limit \(\Phi(b/\sqrt2)\). For a single class
law the channel contracts total variation by at most
\(\kappa=2\Phi(b/2)-1\). This follows by coupling the input laws and
applying the same equal-covariance formula to mismatched input pairs.

The mean of \(\Phi(\|X_1-X_0\|/\sqrt2)\) over the true case and control
references is also an upper limit. Its empirical two-class pair
average can be evaluated on the audit. Given the audited class sizes,
its possible range is \([1/2,\Phi(b/\sqrt2)]\), and a swap of a
sampled identity changes it by at most the range divided by \(m_y\),
the class audit size. For i.i.d.\ audit inputs the sum of squared
normalized ranges is \(1/m_0+1/m_1\). For a finite roster, let \(N_y\)
be the class capacity. Conditional on two choices for the \(i\)-th
revealed identity, couple the remaining choices by transposing those
identities. The other identity will appear later with probability
\((m_y-i)/(N_y-i)\), in which case the completed sets coincide.
The conditional range may therefore be multiplied by
\((N_y-m_y)/(N_y-i)\). If the entire class is sampled, its contribution
is zero. In the radius, we maximize the resulting sum of squared
normalized ranges over the possible integers \(N_y\ge m_y\) with
\(N_0+N_1=N\). Thus no unrevealed class totals enter that correction.
Multiply the resulting square root by the pair-payoff range width
and \(\sqrt{\log(1/\alpha)/2}\). The calibration and three scale
events are combined for this comparator.

For the 512 fixed directions on the sphere, we discretize each
projected value into one of 256 equal cells of width \(h\) on its
known support. For observations in cells \(i,j\), the true separation
is at most \(\min(b,h(|i-j|+1))\). The class bin counts evaluate the
mean of the Gaussian comparison at those upper distances. The one-sided
audit radius uses \(\alpha/512\) for each direction. The resulting
bound covers all 512 fixed reports on the joint event.

We subtract each coordinate pair directly and round each positive
magnitude upward. We divide by the largest enclosed difference before
squaring, rounding the quotients and squares outward. A positive sum
in \(d\) coordinates is enclosed by dividing its computed value by
\(1-2du\), with \(u=2^{-53}\). The square root, rescaling and division
by the calibrated lower noise limit are also rounded upward. Coincident
rows have distance zero. Overflow gives an infinite enclosure. The same
distance matrix supplies the diameter, pair means, the label-free
geometry and the proxy contraction. At separation and noise scale
\(2^{-30}\) the translated two-row example has true AUC
\(\Phi(1/\sqrt2)=0.76024994\). The corrected distance-based and joint
limits cover it in both the two-row and repeated-row rosters.

In the absence of revealed labels, the complete fixed reference
roster still gives information. Let \(H_{ij}\) be the Gaussian
pair upper at the calibrated lower noise scale. The larger
class has at least \(\lceil N/2\rceil\) rows. For each possible
minority row, average the \(\lceil N/2\rceil\) largest off-diagonal
entries of its row of \(H\). The largest such average is an upper
bound valid for all class assignments. To refine it, consider
each possible smaller class size \(k\). For each row compute its
mean across the \(N-k\) largest off-diagonal entries and average
the \(k\) largest row means. This bounds the cross-class mean when
the smaller class has size \(k\). Calculate the corresponding
bound exchanging the two class sizes and take the smaller limit.
The maximum over all \(1\le k\le\lfloor N/2\rfloor\) is a stronger
assignment-free bound, with the top-half bound also available.
Both limits need only the unlabeled geometry and the calibrated
measurement. They participate in the joint choice without
another outcome-sampling event.

We also fix every verified label before computing a geometry upper
limit. Write \(V_0,V_1\) for the verified classes and \(I\) for the
unverified indices. Take \(h_{ij}\) as the pair upper probability
minus one half, rounded up to a multiple of \(2^{-40}\). Put
\(\ell_y(i)=\sum_{j\in V_y} h_{ij}\) and
\(C=\sum_{i\in V_1,j\in V_0}h_{ij}\).
For a completion \(A\subset I\) of the cases, the excess pair sum is
\[
 C+\sum_{i\in I}\ell_1(i)+
 \sum_{i\in A}\left\{\ell_0(i)-\ell_1(i)+\sum_{j\in I\setminus A}h_{ij}\right\}.
\]
Given proposed case counts per stratum, upper-bound each inner sum
by the appropriate number of largest entries toward unverified
controls in each stratum. Select the largest resulting row terms up
to the case quota in each stratum. Repeat with the class roles reversed,
take the smaller bound and divide by the proposed case--control pair
count. The maximum over compatible quotas gives an upper limit after
adding back one half. This procedure uses one stratum for revealed
labels alone, or two strata and the proxy count region for the
same-information comparison. The bound holds on the existing
event defining those quotas.

For independent paired measurements of the same reference input at scale
\(\sigma\), the differences are i.i.d.\ \(N(0,2\sigma^2 I)\).
The squared norm sum divided by \(2\sigma^2\) is chi-square, with degrees
of freedom equal to the number of scalar components. A lower confidence
limit \(\sigma_\ell\) permits computing absolute upper limits at the lower
noise. Additional independent Gaussian noise produces the actual release
by post-processing. This comparison applies within a specified affine
projection. For general reports, the parent release at \(\sigma_\ell\)
still provides a common upper limit. Paired differences test and
estimate the differential component of noise. A component shared by
both repeats can cancel in the differences. A known or experimentally
controlled channel specifies the independence and distributional
conditions used here.

For binary64 paired reads, we first enclose each ideal readout by the
adjacent representable values around the recorded reading. Interval
subtraction gives lower and upper magnitudes for each ideal difference.
For simulated reads, the interval begins at the unit Gaussian
variate. Multiplication by the specified scale and addition of the
reference input both use outward bounds before subtraction. The
simulation thus retains the multiplication's error even when the
scaled noise and reference nearly cancel.
Inversion scales each end of the magnitude interval by its own largest
binary exponent. It computes the two outward square-root sums and
divides them by outward square roots of the corresponding quantiles
before restoring their original units. This keeps each positive
normalized sum away from underflow even when the largest lower and
upper magnitudes come from different reference positions.
Padded library quantiles are used for even degrees of freedom
only when a decimal evaluation of the finite positive chi-square tail
sum validates both tail inequalities. At 70 decimal digits an absolute
\(10^{-48}\) allowance covers its accumulation and exponential errors
for up to 200,000 degrees of freedom and quantiles at most \(10^6\).
Otherwise the upper and lower chi-square quantiles are enclosed using
the Laurent--Massart tail inequalities \cite{laurent}.
The inversion returns the full nonnegative scale range when the
differences are non-finite, the scaled norm vanishes or valid positive
endpoints cannot be represented. A method that needs a positive
lower noise limit then returns \(U=1\). With no finite usable scale
interval the named-score lower limit is zero.
In a mixed-location stress test with one calibration reference at
\(3/8\) and 16,384 at zero, the two-row target had AUC 0.70206.
Across 32 calibrations at \(\sigma=(15/16)2^{-589}\), the old common
scaling gave 0.69047. The new upper limits ranged from 0.70409 to
0.70799 after outward rounding. All 32 audits abstained at 0.70.

For Gaussian pair probabilities we enclose the normal CDF by
binary-grid cubic Hermite interpolation on \([0,8]\), with spacing
\(2^{-8}\), and reflect across zero. The node values use the integrated
power series of \(\exp(-z^2/2)\) in decimal arithmetic. The series
tail is bounded by the first omitted term once its terms decrease.
The node slopes use the Gaussian density. The fourth derivative
satisfies \(\sup_z |(3z-z^3)\phi(z)|<2\), so the interpolation
error is bounded by \(2/(384\cdot256^4)\). Beyond eight the omitted
tail is below \(\phi(8)/8\). An outward allowance of \(2\times10^{-12}\)
covers these errors and the binary64 arithmetic.

\section{Proxy-assisted audit on a fixed roster}

A frozen proxy \(P\in\{0,1\}\) is computed for every reference row.
Conditional on the audit sizes in the two proxy strata, the audit
positives have the hypergeometric law. A two-sided count limit per
stratum gives a common compatible region with total error \(\alpha_p\).
Let \(d_y\) be the following upper bound on the total variation between
the true-label and proxy-label conditional reference laws,
\[
 d_y= 1-\frac{\Pr(P=Y=y)}
                    {\max\{\Pr(P=y),\Pr(Y=y)\}},
\]
where the numerator is bounded below and the denominator above on the
compatible region. The fraction is the normalized common mass of the
two empirical index laws. It bounds total variation after mapping indices
to reference inputs, for arbitrary patterns of proxy disagreement.
In a Hilbert space, the norm of the difference of their mean embeddings
is at most \(d_y\) times the feature diameter. Under the Gaussian
normalization a valid diameter is \(\sqrt{4\sinh(r^2)}\). Using those
errors in (S2) or (S3) gives one upper confidence event for all projections.

We also simulate case--control pairs directly from the full proxy roster
at the lower calibrated noise. The likelihood ratio is evaluated by
Gaussian mixture summation. Payoff intervals cover arithmetic uncertainty.
Independent pairs with a bounded pair payoff
give a Monte Carlo upper confidence limit \(U_P\). The true and proxy output
laws in class \(y\) differ by at most \(\kappa d_y\). Couple the case and
control independently and bound the change in a pair payoff. It follows that
\[
 A^*_Y \le U_P+1-(1-\kappa d_0)(1-\kappa d_1).
 \tag{S4}
\]
We cap at 1 and intersect the two limits from the joint event. The
Monte Carlo comparison covers the simulation targets and candidates
allocated their own simulation error. The Hilbert embedding bound supplies
simultaneous coverage across the entire bank.

\paragraph{Arithmetic of Gaussian mixture comparisons.}
For a release \(w\), the class likelihoods are proportional to
the sums of \(\exp(a_i)\), where
\(a_i=(w/\sigma)^\top(x_i/\sigma)-\|x_i/\sigma\|^2/2\).
The same shift, the maximum computed score, is subtracted inside
both sums. The class normalizing constants cancel when comparing two
likelihood ratios by cross-multiplication. Write \(b_x,b_w\) for
the largest absolute computed coordinate in the scaled reference
and release. The implementation accepts finite values at most
\(2^{20}\). Each scaled coordinate incurs relative error at most
\(2u\) in the normal range. A \(d\)-term dot product has absolute
error at most \(\gamma_{d+2}\) times the sum of term magnitudes.
Apply this bound to the dot product and the sum of squares and
allow one additional addition and subtraction. The resulting
absolute enclosure is \(e=64(d+4)u[1+db_x(b_w+b_x)]\) per shifted
score, including subnormal rounding in scaled coordinates.
The simulator subtracts one common reference row and divides by the
noise scale before generating releases with unit Gaussian noise.
Translation and positive rescaling preserve the likelihood ordering.
The simulator encloses the standardized reference coordinates and
the addition of the unit noise. If \(e_x,e_w\) bound the corresponding
component errors, we add
\(d[e_w(b_x+e_x)+e_x(b_w+b_x+e_x/2)]\)
to the score radius. This term includes the shift in the squared norm.
Missing or unresolved inputs receive the conservative pair interval.
This construction handles releases whose differences would round to
zero or change direction in their original units.

We evaluate the exponentials on \([-32,0]\) with a decimal-computed
grid of step \(2^{-10}\). For \(r\in[0,2^{-10}]\),
\(1-r+r^2/2\) approximates \(\exp(-r)\) with relative error below
\(2\times10^{-10}\), including grid and arithmetic rounding.
Terms below \(-32\) before allowing score error contribute at most
\(2\times10^{-14}\) each. If \(\widehat m\) is the resulting class
mass and \(N\) is the roster size, set
\(e'=e+2\times10^{-10}+8(N+8)u\).
For \(e'<1/8\), the lower and upper mass limits are
\(\widehat m(1-e')\) and \((\widehat m+2\times10^{-14}N)/(1-e')\),
rounded outward. The inequalities \(1-e\le\exp(-e)\) and
\(\exp(e)\le1/(1-e)\) propagate score error. A pair contributes
a definite win or loss only when its cross-product intervals
are separated. All other pairs, including non-finite inputs,
receive \([0,1]\). Bounded-pair confidence limits then apply
to the mean of each endpoint.

The score evaluation uses a label mask distinct from the upper audit.
For a unit linear score on the full roster with reference score \(z_i\),
set \(a_i(\sigma)=N^{-1}\sum_j(\Phi((z_i-z_j)/(\sqrt2\sigma))-1/2)\).
Terms comparing two cases cancel pairwise. The expected AUC of the frozen
score is
\[
 \tfrac12+\frac{\sum_i Y_i a_i(\sigma)}{N\,\pi(1-\pi)}.
\]
The score audit again bounds case counts in the two proxy groups.
Revealed cases contribute exactly. For each group, sort the unverified
coefficients and fill the smallest values up to a compatible number of
cases. The minimizing count is the number of negative coefficients
clipped to the count interval. If the signed numerator lower
limit is positive, use the greatest compatible denominator.
If it is negative, use the smallest compatible positive denominator.
The latter can be obtained at an endpoint of the compatible range for
the total case count after restricting to totals from \(1\) to \(N-1\).
To evaluate at a representative scale and transfer to the true scale, use
\[
 \left|\frac{d}{d\log\sigma}\Phi(d/(\sqrt2\sigma))\right|
 \le (2\pi e)^{-1/2}.
\]
The calculation forms signed score differences before dividing.
For a linear projection of the reference input, an absolute dot-product
error encloses each reference score and an outward interval encloses
the direction norm that multiplies the noise scale. To lower-bound a
pair probability, use the lower difference, divide by its conservative
positive noise factor and evaluate the lower normal-CDF envelope.
The row-mean bounds are rounded down to multiples of \(2^{-40}\).
Sorting and summing these integers gives a conservative compatible
numerator even when its terms cancel. The maximum distance from the
represented reference scale to either endpoint on the log scale
sets the transfer allowance.

The score's own lower limit \(L_s\) is clipped at zero. An optimal-AUC
lower endpoint takes the maximum of \(L_s\) and 0.5, since a constant
score is attainable. The bound for improving the named score uses
\(U-L_s\). In the disjoint design, the two masks occupy separate roles in
a random permutation. A union bound combines their marginal events.
In the single-mask design, the same count box is used once to bound
both class-distribution overlap and the frozen-score numerator. Thus
one count event suffices for both endpoints. In both cases the proxy
and score are developed independently of the evaluation roster.
When the evaluation mask contains one class, the compatible roster
count box can still support a nonzero lower limit. For instance, a
two-row roster with identical scores and one row revealed in either
mask yields a proxy-count lower limit near one half. Direct pair
evaluation on either one-row mask gives lower limit zero.

When choosing between the proxy upper and the direct pair-distance
upper after verification, allocate error to both on the same mask.
We use 0.010 for scale, 0.005 for proxy-pair simulation, 0.020 for
the proxy count box and 0.015 for the three direct pair-distance limits.
The smaller upper and the count-box score lower limit have joint
95\% coverage. The geometry-only bound uses the same scale event
and is also available on that joint event. For the single-procedure comparisons in the paper,
each procedure has its own 95\% coverage and reports a different
estimated interval.

\section{Numerical truth and stress checks}
\label{sec:simulation-designs}

For one-dimensional Gaussian mixture oracle calculations, group the
continuous output into bins of width \(h=0.025\) from \(-6\) to 6 and
two tails. Bin probabilities are Gaussian CDF differences. Saturated bin
ordering supplies an AUC lower bound. For a differentiable density \(p\),
its within-bin constant approximation changes TV by at most
\(h\int |p'|/4\). This is obtained by integrating the bound
\(|p(s)-p(t)|\le\int_{s\wedge t}^{s\vee t}|p'|\); the maximal crossing
factor for a bin is \(h^2/2\). For a unit Gaussian mixture
\(\int |p'|\le\sqrt{2/\pi}\). We add the class tail-mass bound and transfer
by the class-pair coupling. The truth intervals in the bank table use
this deterministic integration error bound.

For multivariate complete-reveal benchmarks, we sample independent
case--control pairs from the fully labeled reference roster and simulate
fresh noise. Predictors use the two exact reference mixtures for that
roster. Two-sided bounded-pair limits account for Monte Carlo error
across the three reported scales per dataset. These benchmark calculations
serve evaluation and are performed after the masked certificate calculations.
The exact complete-roster AUC of the frozen linear score can increase
the benchmark's lower endpoint, because it is attained by an admissible
scoring rule. It does not change the Monte Carlo upper limit.

In the 128-direction study, the three reference coordinates take values
\(\pm0.29\) independently. Conditional outcome risk is 0.92 or 0.08
according to the first sign. For a projected direction, the two latent
translations from the first sign mix with the same noise and independent
shifts from the remaining signs. The latter Gaussian mixture is log-concave:
its log-density second derivative is the conditional variance of its
component shift minus one, and its support in shift is inside
\((-\sqrt2\,0.29,\sqrt2\,0.29)\). Therefore the likelihood ratio for the
two translated laws is monotone. The class mixtures preserve this monotone
likelihood ratio, allowing exact AUC evaluation by a finite weighted sum
of Gaussian comparison probabilities.

For the selected-direction comparator let \(\widehat q_y\) be the
empirical eight-state proportions in class \(y\), with \(m_y\)
verified labels. Apply one-sided Hoeffding to every proper nonempty
state subset in both classes. At audit error \(\alpha\), this gives
joint total variation radii
\(\epsilon_y=\sqrt{\log(2(2^8-2)/\alpha)/(2m_y)}\), capped at one.
For the selected direction, the Gaussian projection multiplies
each radius by its contraction coefficient. We apply the product-law
correction in (S4) to the smaller of the integrated and determinant
upper limits for the empirical mixture.
The joint event permits the same data-dependent direction as in
the density embedding procedure.

For the full-dimensional study, take \(X\) uniform on the radius
\(r=0.55\) sphere in 64 coordinates and let
\(\Prb(Y=1\mid X)=1/2+\beta X_1/r\) with \(\beta=0.46\).
For a unit vector \(v\) and \(S=v^\top X\), rotational symmetry gives
\(\E[X_1\mid S]=v_1S\). Therefore the two conditional densities of
\(S\) tilt its marginal by \(1\pm2\beta v_1S/r\). Under Gaussian
release, \(\E[S\mid W=w]\) increases with \(w\), since its derivative
is the posterior variance in unit-noise coordinates. The best
ranking is ascending or descending according to the sign of \(v_1\).
With independent spherical marginals \(S,S'\), its excess AUC is
\((2\beta |v_1|/r)\E[(S-S')\Phi((S-S')/\sqrt2)]\).
The marginal on \(S/r\) has density proportional to
\((1-u^2)^{(64-3)/2}\). We evaluated the expression using Gauss--Jacobi
quadrature at 96 and 192 nodes. The two results differed by less than
\(6\times10^{-18}\) in double precision.
Independently, the Gaussian CDF is \(1/(2\sqrt\pi)\)-Lipschitz
on the argument \(S-S'\) after scaling by \(\sqrt2\). Since
\(\E(S-S')^2=2r^2/64\), the excess AUC of every direction is at
most \(2\beta r/(64\sqrt\pi)<0.0045\).

In a fresh continuous-support audit, let \(v\) be the normalized
residual of the frozen dense direction after projection off the
verified centroid difference. We compare two Gaussian embedding
conversions with two simultaneous bounds on pair separation.
For the second-moment bound, work in units of the Gaussian scale.
Write \(\mu_y=\E[X\mid Y=y]\) and
\(M_y=\E[XX^\top\mid Y=y]\). The parent feature
\((X/r,XX^\top/r^2)\) has Hilbert norm at most \(\sqrt2\).
The same sample-mean argument as (S1) therefore supplies a joint
radius for the normalized class means and second moments. It
holds for each class projected along every unit \(v\).
For \(D=X_1-X_0\), its projected second moment is
\(v^\top(M_1+M_0)v-2(v^\top\mu_1)(v^\top\mu_0)\).
We add the two second-moment radii and the product perturbation
of the two means to its empirical estimate.
The Gaussian pair bound and Cauchy--Schwarz give
\[
 A_v^*\ \le\ \tfrac12+
 \frac{\sqrt{\E[(v^\top D)^2]}}{2\sqrt{\pi}}.
\]
The same class event covers the chosen direction.

For the direct pair bound, again measure \(X\) and its radius \(r\) in
units of the Gaussian scale. Let \(m=\min(m_0,m_1)>0\), and write
\[
 g_v(x_1,x_0)=\Phi\!\left(\frac{|v^\top(x_1-x_0)|}{\sqrt{2}}\right)
                 -\tfrac12,\qquad
 B=\Phi(\sqrt{2}\,r)-\tfrac12,\qquad L=\frac{1}{2\sqrt{\pi}}.
\]
This function lies in \([0,B]\) and is \(L\)-Lipschitz in the signed
projection. Convexity of pair total variation bounds \(A_v^*\) by
\(\tfrac12+\E g_v(X_1,X_0)\). Let \(\widehat g_v\) be the mean over all
audited case--control pairs. For a fixed matching \(M\) of \(m\)
disjoint pairs, put
\(Z_M=\sup_{\|v\|\le 1}(\E g_v-\widehat g_{v,M})\).
Conditional on the class assignments, the matched pairs are independent.
Symmetrization and scalar Lipschitz contraction give
\[
 \E Z_M\ \le\ \frac{2L}{m}\E\left\|
       \sum_{i=1}^{m}\varepsilon_i(X_{1i}-X_{0i})\right\|
       \ \le\ \frac{4Lr}{\sqrt m}.
\]
The first inequality uses the supremum without an absolute value.
Replacing one pair changes \(Z_M\) by at most \(B/m\). Its bounded
differences moment generating function is therefore bounded by
\(\exp(t\,4Lr/\sqrt m+t^2B^2/(8m))\) for \(t\ge 0\).
Average over a uniform matching of the available cases and controls.
Every cross-pair has the same weight in the averaged matched mean.
Taking the supremum and the exponential before averaging can only
increase the result. The full cross-pair mean thus obeys the same
moment generating function bound, yielding simultaneously over \(v\)
with probability at least \(1-\alpha\)
\begin{equation}
 A_v^*\ \le\ \tfrac12+\widehat g_v+
      \frac{4Lr}{\sqrt m}+B\sqrt{\frac{\log(1/\alpha)}{2m}}.
 \tag{S5}
\end{equation}
The implementation uses the upper edge of each binned pair distance
and caps the result by \(\tfrac12+B\). With a missing class it returns
that structural cap. All label methods in the comparison use the
same radius, scale and audited labels. They each use their own 0.05
error allocation. A choice across methods would require a joint
allocation.

The near-threshold experiments use the same spherical reference with
\(Y=\mathbf 1\{X_1>0\}\) and select the verified centroid direction.
Their noise scales, fixed before the audits, target aligned AUCs of
0.548 and 0.556. Let \(T=v^\top X/r\) and \(a=|v_1|\) after orienting
\(v\) to have nonnegative first coordinate. Conditional on \(T=t\),
\(X_1/r=at+\sqrt{(1-a^2)(1-t^2)}\,Q\), where \(Q\) has the first-coordinate
law on the unit sphere in 63 dimensions. This gives a nondecreasing
conditional case probability \(p(t)\). The Gaussian release preserves
the ordering: differentiation of \(\E[p(T)\mid W=w]\) yields a
positive scale factor times \(\operatorname{Cov}(p(T),T\mid W=w)\ge 0\).
The Bayes AUC is therefore the mean of
\(\Phi((S_1-S_0)/(\sqrt2\,\sigma))\) for independent unnoised
class coordinates \(S_y=rT_y\) in the original units.
We enclose the cell masses of each class using the exact spherical
marginal probabilities and the endpoint values of \(p\) and \(1-p\).
We then use the extreme signed pair gaps over each pair of cells.
The 32,768-cell brackets were at most 0.00044 wide. Independent
quadrature checked both scales at four alignments, including the
aligned direction.

\begin{table}[htbp]
\centering
\small
\begin{tabular}{lrrrrrr}
\toprule
Regime & Labels & Determinant & Density & Direct pair & Pair moments & Geometry\\
\midrule
Below 0.55 & 2,048 & 0.64049 & 0.67253 & 0.59628 & 0.67085 & 0.88635\\
           & 4,096 & 0.61262 & 0.64304 & 0.58244 & 0.64436 & 0.88635\\
           & 8,192 & 0.59323 & 0.62116 & 0.57270 & 0.62348 & 0.88635\\
Above 0.55 & 2,048 & 0.67491 & 0.70709 & 0.61125 & 0.69975 & 0.92087\\
           & 4,096 & 0.63846 & 0.67121 & 0.59526 & 0.66860 & 0.92087\\
           & 8,192 & 0.61385 & 0.64495 & 0.58433 & 0.64429 & 0.92087\\
\bottomrule
\end{tabular}
\caption{Median upper endpoints in the two near-threshold regimes
with 48 independent audits per row. Every procedure covered all
selected truth brackets. For each row and each procedure, the counts
of correct exclusions, false exclusions, truth-bracket misses and
numerical fallbacks were all zero.}
\label{tab:near_threshold_sphere}
\end{table}

In the product experiment \(Y\) is the sign of the product of two latent
bits. The bits are uniform signs with amplitude 0.38 and the remaining
coordinates are nuisance inputs independent of the outcome. With unit
noise the Bayes ranking is the product of the two hyperbolic tangents of
0.38 times the measured coordinates. We verify the continuous benchmark
with 1,048,576 independent pairs and a simultaneous error allowance for
that reference. Each single coordinate has AUC \(1/2\). The 512-variable
experiment includes all nuisance coordinates when computing the parent
certificate.

\section{Fixed digital measurements and nonidentification}

For a roster with state sizes \(n_j\) and compatible case counts \(k_j\),
the optimal AUC is
\[
 \tfrac12+
 \frac{\sum_{j<k}|n_k k_j-n_j k_k|}
 {2(\sum_j k_j)(\sum_j (n_j-k_j))}.
\]
This is the selective-verification basis of version 1. Exact or conservative
count boxes are built with stratum-conditional hypergeometric inversion.
At a nonnegative AUC excess threshold, the numerator minus the threshold
times the denominator is convex in the counts. A vertex maximizes it
over a box. The finite-state method can certify directional signed
comparisons and retain joint constraints beyond the separate box.
Noiseless native unique rows leave room for arbitrary label variation,
so complete finite-roster ranking can be perfect by allocating a separate
state to every row.

In an unrestricted continuous population, let inputs be uniform and
partition their domain into \(M\) blocks with equally likely halves.
Each randomly signed alternative assigns labels deterministically within a
block and achieves AUC 1. Draw the signs once for the entire sample.
On the event that all sampled blocks differ, the mixed sample law is
identical to independent fair labels. Its total variation distance to the
null is at most \(n(n-1)/(2M)\), a bound on the collision probability.
An honest upper bound must reach 1 with probability at least
\(1-\alpha-n(n-1)/(2M)\) under the null for this family. Taking \(M\) arbitrarily
large shows why observed data alone cannot guarantee informative
unrestricted continuous ceilings.